\documentclass[letterpaper]{article} 
\usepackage[preprint]{aaai2027}  
\usepackage[hyphens]{url}  
\usepackage{graphicx} 
\usepackage{natbib}  
\usepackage{caption} 
\usepackage{algorithm}
\usepackage{algorithmic}

\usepackage{booktabs}

\usepackage{amsmath}
\usepackage{amssymb}
\usepackage{amsfonts}
\DeclareMathOperator*{\argmax}{arg\,max}

\usepackage{multirow}
\usepackage{subcaption}

\usepackage{array}

\newcommand{\Results}{\par\noindent\textbf{Results.}\ }
\newcommand{\Analysis}{\par\noindent\textbf{Analysis.}\ }

\usepackage[most]{tcolorbox}
\newcommand{\pvar}[1]{\texttt{\{#1\}}}
\tcbset{
  promptcard/.style={
    enhanced,
    colback=white,
    colframe=black,
    colbacktitle=black,
    coltitle=white,
    fonttitle=\bfseries\small,
    fontupper=\small\raggedright,
    boxrule=0.8pt,
    arc=2pt,
    left=8pt,right=8pt,top=6pt,bottom=6pt,
    attach boxed title to top left={yshift=-2.2mm,xshift=4mm},
    boxed title style={
      colback=black,
      colframe=black,
      arc=2pt,
      boxrule=0pt,
      left=5pt,right=5pt,top=1.5pt,bottom=1.5pt,
    },
  },
}
\newtcolorbox{promptbox}[1]{promptcard, title={#1}}
\newtcolorbox{promptbox*}[1]{promptcard, width=\textwidth, title={#1}}
\title{V-Socrate: Socratic Multi-Agent Keyframe Selection for Long Video Understanding}

\author{
    Jiepeng Zhou\textsuperscript{\rm 1}\equalcontrib\thanks{Project leader.},
    Huanyao Zhang\textsuperscript{\rm 2}\equalcontrib,
    Jin Cui\textsuperscript{\rm 3}\equalcontrib,
    Shen Li\textsuperscript{\rm 4},\\
    Jiaye Lin\textsuperscript{\rm 5},
    Yongqiang Zhao\textsuperscript{\rm 2},
    Hongzhen Huang\textsuperscript{\rm 1},
    Linyu Li\textsuperscript{\rm 2},
    Guang Liu\textsuperscript{\rm 6}\corresponding
}
\affiliations{
    \textsuperscript{\rm 1}HKUST(GZ) \quad
    \textsuperscript{\rm 2}PKU \quad
    \textsuperscript{\rm 3}XJTU \quad
    \textsuperscript{\rm 4}CQU \quad
    \textsuperscript{\rm 5}Meituan \quad
    \textsuperscript{\rm 6}BAAI\\
    jzhou827@connect.hkust-gz.edu.cn,
    liuguang@baai.ac.cn
}

\begin{document}

\maketitle

\begin{abstract}
Multimodal large language models encode videos as visual tokens, but hour-long inputs quickly
exceed practical context and compute budgets, motivating compact, question-relevant keyframe
selection as a practical strategy for long-video question answering. Many training-free
selectors use one-shot relevance or coverage scores and may miss temporally sparse evidence.
Iterative video agents reduce this risk but often couple evidence acquisition with answering
or use proprietary LLMs as selectors, limiting open-source reproducibility. We therefore present
\textbf{V-Socrate}, a training-free, duration-aware \textbf{explore-then-verify} framework
that decouples candidate-frame exploration from full-resolution visual verification. In
Phase~I, the Selection Agent directly explores the raw video and proposes candidate frame IDs;
in Phase~II, an independent Reflector Agent inspects the corresponding frames at full resolution
and either returns targeted feedback for re-exploration or confirms the set for the frozen
downstream VLM. Experiments across three open-source VLMs on LongVideoBench and Video-MME show
that V-Socrate generally improves accuracy while passing fewer frames to the downstream VLM.
With Qwen3-VL-8B, it reaches $66.19$ on LongVideoBench, outperforming the strongest
frame-selection baseline by $3.21$ points while using $12.5\%$ fewer frames than Uniform. On
Video-MME, it reaches $67.22$ overall and outperforms Uniform by $1.33$ points across the
$1{,}800$ medium- and long-video questions. It also outperforms existing video-agent pipelines
under matched open-source backbones.
\end{abstract}


\section{Introduction}

Multimodal large language models (MLLMs) have substantially advanced video
understanding~\cite{llava-onevision-li2024llava,internvl-zhu2025internvl3,
qwen3-vl-bai2025qwen3}, yet encoding hour-long streams as visual tokens quickly
exceeds the practical context and compute budgets of standard backbones. Under
a constrained frame budget, retrieval-style selectors and agentic video
pipelines therefore face the same problem: deciding which frames to pass to the
downstream model. This creates a tension between broad temporal coverage and precise localization
of question-relevant evidence, especially when that evidence is temporally sparse.

Prior work on long-video evidence acquisition broadly follows two paradigms:
frame-selection methods---including retrieval-style selectors (e.g., Uniform,
CLIP, AKS~\cite{aks-tang2025adaptive}, and FOCUS~\cite{focus-zhu2025focus})
and learned selectors such as ReaSon~\cite{reason-zhou2026reason}---and
agentic video pipelines (e.g.,
VideoTree~\cite{videotree-wang2024videotree},
VideoSeek~\cite{videoseek-lin2026videoseek},
DVD~\cite{dvd-zhang2026deep}, VCA~\cite{vca-yang2024vca}, and
VideoChat-A1~\cite{videochat-a1-wang2026videochat}).
Retrieval-style selectors typically rank frames in a single pass without
explicitly verifying whether the resulting frame set provides sufficient
evidence, and their fixed policies often do not account for video duration.
ReaSon explicitly optimizes predictive sufficiency and causal necessity, but
relies on a learned policy trained with answer-supervised and counterfactual
rewards rather than training-free, test-time evidence verification. Agentic
pipelines alleviate one-shot selection through multi-step exploration.
However, exploration alone does not ensure that the collected frames contain
sufficient visual evidence: a search trajectory may drift, while sparse or
fine-grained cues may remain overlooked or inadequately inspected. Recent
systems such as VCA and VideoChat-A1 introduce self-generated relevance scoring
and answer-confidence reflection, respectively; however, these checks remain
conditioned on the explorer's own search and do not
independently audit the proposed evidence set before it is passed to a frozen
downstream answerer. Moreover, systems developed around proprietary backbones
may not transfer reliably to open-source models.

These limitations motivate us to separate visual-evidence exploration from
verification. This separation echoes dual-process views of reasoning, in which
an exploratory process proposes candidates and a deliberative process evaluates
them before a decision is made~\cite{dptagent-zhang2025leveraging,
talk-reasoner-christakopoulou2024agents}. Assigning these roles to separate
agents provides an independent check on the proposed evidence, rather than
requiring the selector to evaluate its own search trajectory. Their interaction
is Socratic in spirit: one agent proposes a frame set, while the other questions
whether it contains sufficient visual evidence and redirects the exploration
when it does not~\cite{socraticlm-liu2024socraticlm,ssr-shi2025ssr}. This
proposal--critique process is also related to generate-and-critique language
agents, where evidence-grounded feedback supports iterative
refinement~\cite{self-refine-madaan2023self,reflexion-shinn2023reflexion,
critic-gou2023critic}. Building on these ideas, we introduce
\textbf{V-Socrate}, a training-free, duration-aware
\emph{explore-then-verify} framework that selects visual evidence for a frozen
downstream MLLM rather than answering the question itself.

V-Socrate operationalizes this proposal--critique principle through two
coupled phases. Throughout the process, a VideoIndex provides
scene-level index lookup and on-demand frame decoding, while a Duration Router
conditions the Selection Agent's exploration breadth and the Reflector's Reflection strictness 
on video length. In Phase~I, the Selection Agent performs ReAct-style~\cite{react-yao2022react}
exploration over grid-based visual observations, using a compact toolkit to
cover the timeline, locate question-relevant regions, and extract fine-grained
evidence before handing the candidate frame IDs to the Reflector.
In Phase~II,
the independent Reflector Agent decodes the same frame IDs at full resolution
and inspects the corresponding frames individually. If the evidence is
insufficient, it returns a reason and a targeted suggestion to initiate another
exploration round; otherwise, it confirms the frame set for the frozen
downstream MLLM. This resolution split limits visual-token use during exploration while
preserving visual detail during Reflection.

Experiments across three open-source MLLMs on
LongVideoBench~\cite{longvideobench-wu2024longvideobench} and
Video-MME~\cite{videomme-fu2025video} show that V-Socrate generally improves
accuracy over existing frame selectors. With Qwen3-VL-8B, it outperforms the
strongest frame-selection baseline by $3.21$ points on LongVideoBench while
using $12.5\%$ fewer frames than Uniform; on Video-MME, it reaches $67.22$
overall and outperforms Uniform by $1.33$ points across the medium-
and long-video questions. It also outperforms the video-agent
pipelines under matched open-source backbones.

In summary, our main contributions are as follows:
\begin{itemize}
    \item We recast long-video keyframe selection as a Socratic
    \emph{explore-then-verify} collaboration: a Selection Agent proposes evidence,
    and a Reflector challenges its sufficiency before answering.

    \item We instantiate V-Socrate as a training-free, duration-aware framework
    combining frame exploration, targeted Reflector feedback, and
    duration-aware routing to iteratively revise evidence for a frozen downstream MLLM.

    \item Experiments across three open-source MLLMs on LongVideoBench and
    Video-MME demonstrate that V-Socrate improves long-video question answering
    with compact frame sets and outperforms the evaluated video-agent pipelines
    under matched backbones.
\end{itemize}


\section{Related Work}

\paragraph{Keyframe selection for long video understanding.}
Because MLLMs cannot ingest every frame of a long video, prior work selects
compact visual evidence for downstream reasoning. \emph{Naive} baselines
sample uniformly or retrieve frames by CLIP~
\cite{clip-radford2021learning} image--text similarity, but may miss decisive
evidence. \emph{Training-based} methods such as
SeViLA~\cite{sevila-yu2023self},
Frame-Voyager~\cite{frame-voyager-yu2024frame}, learned MLLM selectors~
\cite{mllm-hu2025m}, and ReaSon~\cite{reason-zhou2026reason} learn
question-conditioned selection. ReaSon further models predictive sufficiency
and causal necessity through answer-supervised and counterfactual rewards.
\emph{Training-free} methods include AKS~\cite{aks-tang2025adaptive}, which
balances relevance and temporal coverage; FOCUS~\cite{focus-zhu2025focus},
which explores clips in a bandit style; and KTV~\cite{ktv-song2026ktv},
which clusters diverse frames and prunes redundant visual tokens. These
methods optimize relevance, coverage, diversity, or training-time objectives,
but do not independently verify at test time whether the final evidence set
is sufficient. V-Socrate instead audits proposed evidence with an independent
Reflector, initiates targeted re-exploration when evidence is missing, and
adapts both stages to video duration.

\paragraph{Agentic video understanding.}
A complementary line treats long-video understanding as an agentic process
that inspects the video over multiple steps. VideoAgent~
\cite{videoagent-fan2024videoagent} maintains structured memory and
iteratively queries the video with tools, while VideoTree~
\cite{videotree-wang2024videotree} builds an adaptive tree-structured
representation for reasoning. VCA~\cite{vca-yang2024vca} uses self-generated
relevance scores to guide segment-level tree search, and
VideoChat-A1~\cite{videochat-a1-wang2026videochat} progressively selects and
partitions relevant shots through chain-of-shot reasoning. Search-style agents
such as VideoSeek~\cite{videoseek-lin2026videoseek} and
DVD~\cite{dvd-zhang2026deep} actively seek evidence through tool use, whereas
LLoVi~\cite{llovi-zhang2024simple} and
DrVideo~\cite{drvideo-ma2025drvideo} reason over caption-based video
representations. These pipelines enable adaptive evidence acquisition, but
typically couple exploration and answer generation within a shared agentic
trajectory. Some also rely on caption-mediated representations or proprietary
planners, which may discard fine-grained visual details or hinder open-source
transfer. V-Socrate instead decouples evidence acquisition from answering:
role- and context-separated Selection and Reflector agents operate on visual
frames and produce a verified evidence set for a frozen downstream VLM, using
open-source backbones without training.

\paragraph{Self-reflection and verification in LLM agents.}
Our design draws on language-agent methods that critique and revise their
outputs. ReAct~\cite{react-yao2022react} provides a reasoning--action cycle,
while Self-Refine, Reflexion, and CRITIC~
\cite{self-refine-madaan2023self,reflexion-shinn2023reflexion,
critic-gou2023critic} introduce explicit critique and revision. Socratic
methods~\cite{socraticlm-liu2024socraticlm,ssr-shi2025ssr} further separate
proposal from critique. In video understanding,
VideoChat-A1~\cite{videochat-a1-wang2026videochat} reflects on its own answer
confidence to decide whether shot exploration should continue. V-Socrate
instead applies this separation to keyframe selection and verifies the
proposed evidence itself: a context-separated Reflector inspects
full-resolution frames without access to the selector's search trajectory and
returns targeted, duration-aware feedback for re-exploration.

\section{Methodology}

\begin{figure*}[t]
  \centering
  \includegraphics[width=\textwidth]{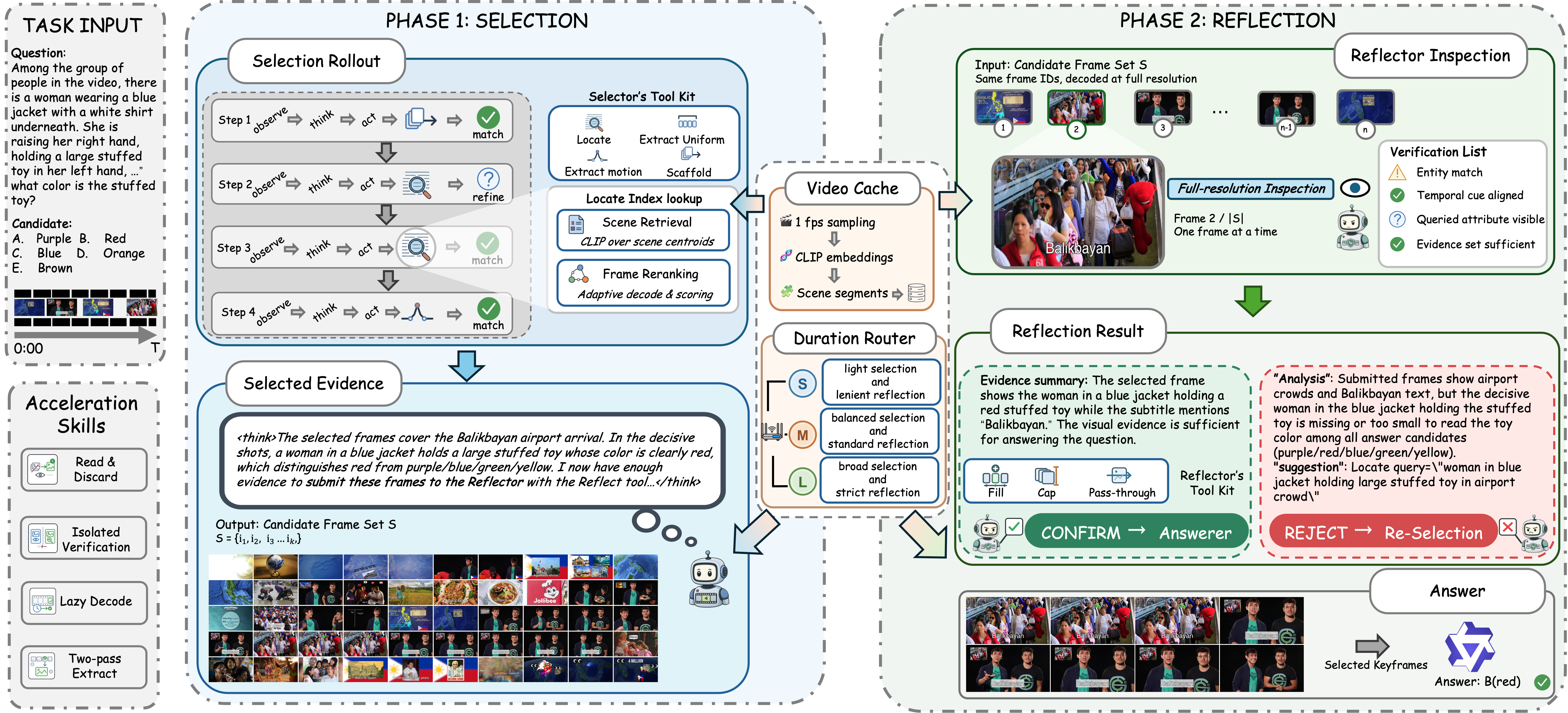}
  \caption{Overview of V-Socrate. A Selection Agent explores the video and
  proposes a candidate frame set; an independent Reflector Agent verifies it at
  full resolution and either returns feedback for another round or confirms and
  shapes the final set. A duration router adapts both stages to video length.}
  \label{fig:framework}
\end{figure*}

In this section, we introduce \textbf{V-Socrate}, a training-free
explore-then-verify framework that selects keyframes for long-video question
answering on open-source backbones. Given a long video $V$, a natural-language
question $q$, and candidate answers $\mathcal{A}=\{a_1,\dots,a_m\}$, the goal
is \emph{not} to answer $q$ directly. Instead, V-Socrate returns a compact
frame set $S=\{f_{i_1},\dots,f_{i_k}\}$ to a frozen downstream VLM $g$, which
produces $g(q,\mathcal{A},S)$. Let $\mathcal{F}(V)$ denote all decodable frames
of $V$. V-Socrate caches a $1$\,fps subset as a searchable index for coarse
exploration, while localized tools may decode denser frames from
$\mathcal{F}(V)$ on demand. We seek
\begin{equation}
    S^{\star} \;=\; \argmax_{S\subseteq\mathcal{F}(V),\,|S|\le K}\;
    \mathbb{1}\!\left[\, g(q,\mathcal{A},S)=a^{\star} \,\right],
    \label{eq:objective}
\end{equation}
where $a^{\star}$ denotes the ground-truth answer used only to formalize the selection
objective, and $K$ bounds the visual-token cost. As illustrated in
Figure~\ref{fig:framework} and Algorithm~\ref{alg:vsocrate}, V-Socrate couples two
independent agents with a duration-aware router. A \emph{Selection Agent} explores a cached
video index through a ReAct toolset and proposes candidates. A \emph{Reflector Agent}
performs Reflection on the proposal. It either returns feedback for another round or
confirms the set and invokes one of the tools in \texttt{Reflector.tools}. We describe the 
router and both agents below. Tool mechanics and
efficiency settings are deferred to Appendix~\ref{app:impl}.

\begin{figure*}[t]
  \centering
  \includegraphics[width=\textwidth]{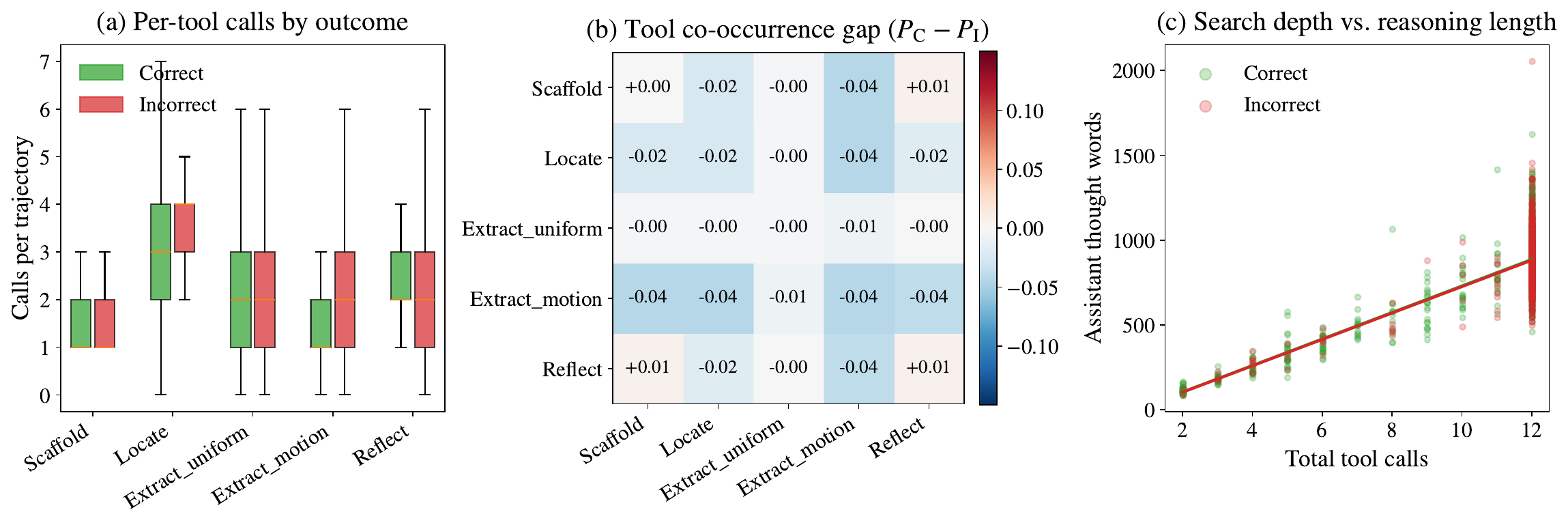}
  \caption{Selection Agent behavior on Video-MME, grouped by downstream
  answer correctness. (a) Per-tool call distributions. (b) Difference in
  joint tool-use probability between correct and incorrect trajectories.
  (c) Assistant thought length as a function of search depth. Tool frequencies
  are similar across outcomes, while serialized trace length grows with search
  depth.}
  \label{fig:trajectory}
\end{figure*}

\subsection{Duration-Aware Routing}
\label{sec:router}

A single duration router, keyed on the length of $V$, makes selection and
verification \emph{situation-dependent} rather than fixed across all videos. Short
clips favor lighter exploration and lenient Reflection. Medium and long videos
instead favor broad temporal coverage and separate localization of multiple
events. For these videos, Reflection is stricter about frame count, timeline
coverage, and state changes. The router realizes this profile through prompt conditioning;
concrete thresholds are listed in Appendix~\ref{app:router}. Independently of the
router, the prompts also provide guidance by question type. A localized
perception query calls for precise moments. A temporal or ordering query
instead requires multiple states and the transitions between them. This
guidance tells the Selection Agent \emph{how} to approach, not
only \emph{where} to look.

For scalability, V-Socrate caches the VideoIndex on disk and bounds the
Selection Agent's context; further efficiency details are provided in
Appendix~\ref{app:efficiency}.

\begin{algorithm}[!t]
\caption{V-Socrate keyframe selection}
\label{alg:vsocrate}
\begin{algorithmic}[1]
\STATE \textbf{Input:} video $V$, question $q$, candidates $\mathcal{A}$
\STATE \textbf{Output:} keyframe set $S$
\STATE $\mathcal{I} \leftarrow \textsc{Preprocess}(V)$
  \hfill\COMMENT{1\,fps + CLIP + scenes, cached}
\STATE $\rho \leftarrow \textsc{DurationRouter}(\mathrm{len}(V))$
  \hfill\COMMENT{routing profile}
\STATE initialize Selection Agent memory with $q,\mathcal{A},\rho$
\STATE $r \leftarrow 0$
  \hfill\COMMENT{rejection counter}
\WHILE{true}
  \IF{step budget exhausted}
    \STATE $\textit{tool} \leftarrow \texttt{Reflect}$
      \hfill\COMMENT{force hand-off}
  \ELSE
    \STATE $(\textit{thought},\textit{tool},\textit{params}) \leftarrow \textsc{SelectionAgent.step}()$
  \ENDIF
  \IF{$\textit{tool} = \texttt{Reflect}$}
    \STATE $C \leftarrow$ current candidate frames
    \STATE $v \leftarrow \textsc{Reflector.runReflection}(C, q, \mathcal{A}, \rho)$
    \IF{$v = \texttt{CONFIRM}$ \textbf{or} $r + 1 \ge r_{\max}$
      \textbf{or} step budget exhausted}
      \STATE $\textit{reflector\_tool} \leftarrow
        \textsc{Reflector.selectTool}(\rho)$
        \hfill\COMMENT{\texttt{fill / cap / pass\_through}}
      \STATE $S \leftarrow
        \textsc{Execute}(\textit{reflector\_tool}, C, \mathcal{I})$
      \STATE \textbf{break}
    \ELSE
      \STATE inject $v.\textit{reason}, v.\textit{suggestion}$ into memory
      \STATE $r \leftarrow r + 1$
    \ENDIF
  \ELSE
    \STATE $O \leftarrow \textsc{Execute}(\textit{tool},\textit{params},\mathcal{I})$
    \STATE append $O$ as observation; prune older images
  \ENDIF
\ENDWHILE
\STATE \textbf{return} $S$
\end{algorithmic}
\end{algorithm}

\subsection{Selection Agent}
\label{sec:selection}

The Selection Agent is a VLM that explores the VideoIndex through a
\emph{Think$\rightarrow$Act$\rightarrow$Observe} ReAct loop. At each step it
emits a thought and a tool call. The tool returns a small grid of candidate
frames. The agent then updates a compact textual evidence ledger that records
what has been \emph{seen}, what is still \emph{missing}, and what to do
\emph{next}. Exploration continues until the agent invokes Reflect or reaches
its step budget. Five tools span a
breadth-to-precision spectrum:
\begin{itemize}
    \item \textbf{Scaffold}: returns query-weighted skeleton frames spanning
    the whole timeline, anchoring long-video coverage.
    \item \textbf{Locate}: retrieves the best-matching frame from each of the
    top-ranked scenes via two-stage CLIP retrieval.
    \item \textbf{Extract\_uniform}: densely samples high-resolution frames
    inside a relevant span (local magnifier).
    \item \textbf{Extract\_motion}: returns motion-peak frames and context to
    capture actions and state transitions.
    \item \textbf{Reflect}: submits the current candidate set to the Reflector
    and terminates the exploration round.
\end{itemize}
A typical trajectory starts with Scaffold, jumps with Locate, refines with
Extract\_\{uniform, motion\}, and hands off via Reflect. Bin-cover, adaptive
re-sampling rates, and NMS settings are given in Appendix~\ref{app:selection}.

\subsection{Reflector Agent}
\label{sec:reflector}

The candidate set from the Selection Agent is never sent to the downstream VLM
directly. An independent
Reflector Agent, implemented as a separate VLM endpoint, performs Reflection by inspecting the submitted frames at
\emph{full resolution} (the same resolution the answerer will see) and issues
\texttt{CONFIRM} or \texttt{REJECT}. A rejection carries structured
\{\textit{reason}, \textit{suggestion}\} feedback that is injected back into
the Selection Agent. The agent then performs a targeted search for the named
gaps. The loop is capped at $r_{\max}$ rejections, after which the set is
force-confirmed.

At loop termination, one of three duration-aware tools in \texttt{Reflector.tools} reshapes the
candidate set for the downstream VLM. Short and long videos fail in different
ways, so the router applies a different remedy to each:
\begin{itemize}
    \item \textbf{Reflector.fill} (short) retains submitted frames and adds uniformly
    spaced context frames, preventing overly sparse evidence on short, dense timelines.
    \item \textbf{Reflector.cap} (long) merges submitted and Scaffold frames for broader
    coverage, preventing concentration in a narrow temporal span while downsampling only
    the added frames under a fixed ceiling.
    \item \textbf{Reflector.pass\_through} (medium) returns the submitted set unchanged
    when it already balances density and coverage, avoiding unnecessary reshaping.
\end{itemize}
A Reflector tool is invoked after Reflection or force-confirmation. Exact length thresholds 
and target/ceiling sizes are reported in Appendix~\ref{app:reflector}.

\section{Experimental Setup}

\begin{figure*}[t]
    \centering
    \begin{subfigure}[t]{0.32\textwidth}
        \centering
        \includegraphics[width=\linewidth]{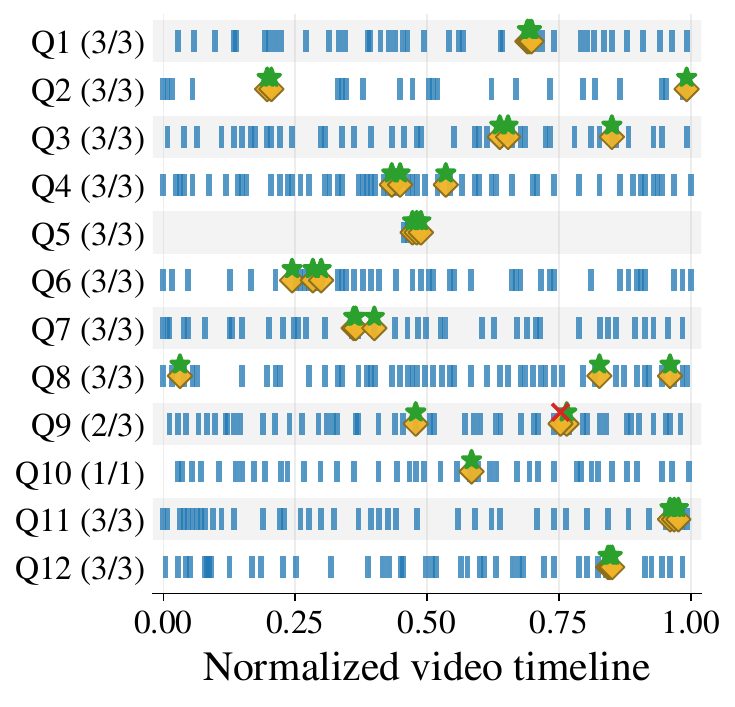}
        \caption{V-Socrate (mean R@1${=}0.972$)}
        \label{fig:oracle_vsocrate}
    \end{subfigure}
    \hfill
    \begin{subfigure}[t]{0.32\textwidth}
        \centering
        \includegraphics[width=\linewidth]{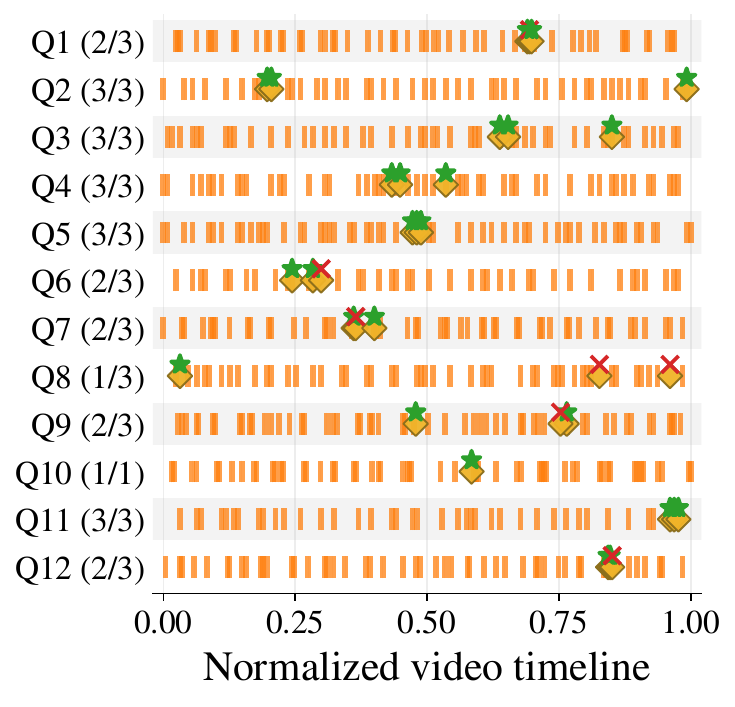}
        \caption{AKS (mean R@1${=}0.806$)}
        \label{fig:oracle_aks}
    \end{subfigure}
    \hfill
    \begin{subfigure}[t]{0.32\textwidth}
        \centering
        \includegraphics[width=\linewidth]{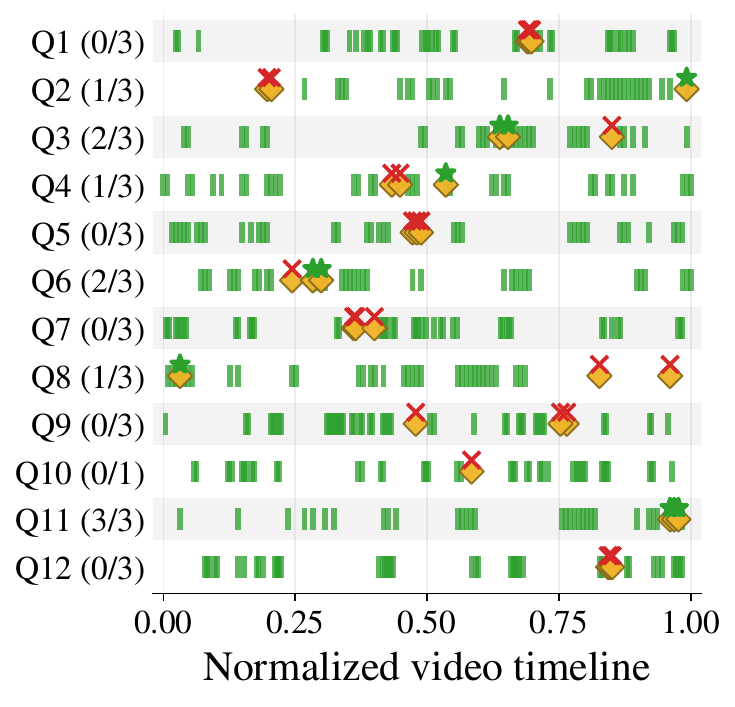}
        \caption{FOCUS (mean R@1${=}0.278$)}
        \label{fig:oracle_focus}
    \end{subfigure}
    \par\vspace{1mm}
    \includegraphics[width=0.92\textwidth]{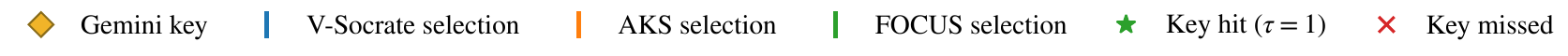}
    \caption{Keyframe hit alignment on LongVideoBench $3600$\,s cases
    ($n{=}12$) against a Gemini-2.5-Pro oracle.
    Gold diamonds mark oracle keys, and colored ticks mark selected frames.
    A green star indicates a hit within $\tau{=}1$ grid step; a red
    $\times$ indicates a miss. The centered legend applies to all panels.
    V-Socrate recovers nearly all oracle keys, while single-pass selectors
    miss more often or cluster away from decisive moments.}
    \label{fig:oracle}
\end{figure*}

\paragraph{Benchmarks.}
We evaluate on two widely used long-video question answering benchmarks.
\textbf{LongVideoBench}~\cite{longvideobench-wu2024longvideobench} targets referring reasoning over
long videos and stratifies questions by duration
(15\,s, 60\,s, 600\,s, and 3600\,s). We report results on its
validation set ($1{,}337$ questions spanning $15$--$3600$\,s).
\textbf{Video-MME}~\cite{videomme-fu2025video} provides a complementary,
duration-diverse testbed whose questions cover short, medium, and long
videos (S/M/L). We evaluate all frame-selection methods on Video-MME
($2{,}700$ questions; $900$ per duration bucket). Both benchmarks are
evaluated in the subtitle-free setting so that accuracy reflects visual
evidence rather than transcript cues.

\paragraph{Baselines.}
We compare against two families of methods and additionally report
closed-source / strong models for reference. 
\emph{(i) Retrieval-style frame selectors:} \textbf{Uniform},
\textbf{CLIP}~\cite{clip-radford2021learning}, \textbf{AKS}~\cite{aks-tang2025adaptive},
and \textbf{FOCUS}~\cite{focus-zhu2025focus}, each producing a frame set for a
shared frozen answerer.
\emph{(ii) Agentic video pipelines:} \textbf{VideoTree}~\cite{videotree-wang2024videotree},
\textbf{VideoSeek}~\cite{videoseek-lin2026videoseek}, and \textbf{DVD}~\cite{dvd-zhang2026deep},
reproduced on a shared open-source backbone.
\emph{(iii) Closed-source / strong models (reference only).}
To contextualize absolute performance, we also run several
proprietary and large VLMs under direct inference, including
Gemini-2.5-Pro, Claude-Opus-4.6, GPT-4o, Doubao-1.5-thinking-vision-pro,
GLM-4.6V, and Qwen2.5-VL-72B. Their scores appear in the upper block
of Table~\ref{tab:main}. These results are \emph{not} frame-selection
baselines; they serve only as reference points for what strong end-to-end
video models achieve without our selection pipeline.

\paragraph{Metrics.}
We report two complementary metrics.
\emph{Effectiveness:} multiple-choice \textbf{accuracy} (\%) overall and per
duration bucket, following standard practice.
\emph{Answerer-side cost:} the average number of \textbf{selected frames}
(Fr.) passed to the downstream answerer. This metric proxies the answerer's
visual-input cost, not the end-to-end cost of selection, Reflection, and answering. We
seek higher accuracy with a comparable or smaller answerer input.
An end-to-end accounting of model calls, computed tokens, latency, and
one-time indexing cost is provided in Appendix~\ref{app:end_to_end_cost}.

\paragraph{Evaluation protocol.}
Retrieval-style selectors and agentic pipelines are evaluated under different but internally
matched protocols. For retrieval-style selectors, each method produces a frame set for the
\emph{same} frozen answerer, so performance differences primarily reflect frame selection. All
methods use CLIP ViT-B/32 wherever retrieval-based frame scoring is required, while preserving
their original selection algorithms. Selected frames are evaluated with three open-source MLLM
answerers: \textbf{Qwen3-VL-8B-Instruct}~\cite{qwen3-vl-bai2025qwen3},
\textbf{InternVL3-8B}~\cite{internvl-zhu2025internvl3}, and
\textbf{LLaVA-OneVision-7B}~\cite{llava-onevision-li2024llava}.
For agentic pipelines, we reproduce VideoTree, VideoSeek, DVD, and V-Socrate using
\textbf{Qwen3-VL-8B-Instruct} as the shared agent and answerer backbone.
V-Socrate uses at most $12$ ReAct steps and $4$ Reflector rejections
(Table~\ref{tab:hparams}). Full reproduction details are provided in
Appendix~\ref{app:repro}.

\section{Experimental Results}

\subsection{Effectiveness against retrieval-style selectors}
\newcommand{\best}[1]{\textbf{#1}}
\newcommand{\rankb}[1]{\underline{#1}}

\begin{table*}[t]
\centering
\small
\setlength{\tabcolsep}{4pt}
\renewcommand{\arraystretch}{1.15}
\begin{tabular*}{\textwidth}{@{\extracolsep{\fill}}
  l
  c
  ccccc
  c
  cccc
  @{}}
\toprule
& \multicolumn{6}{c}{\textbf{LongVideoBench}}
& \multicolumn{5}{c}{\textbf{Video-MME}} \\
\cmidrule(lr){2-7}\cmidrule(l){8-12}
\textbf{Method}
  & \textbf{Fr.}$\downarrow$
  & {15\,s}$\uparrow$ & {60\,s}$\uparrow$ & {600\,s}$\uparrow$ & {3600\,s}$\uparrow$ & \textbf{Overall}$\uparrow$
  & \textbf{Fr.}$\downarrow$
  & {S}$\uparrow$ & {M}$\uparrow$ & {L}$\uparrow$ & \textbf{Overall}$\uparrow$ \\
\midrule
\multicolumn{12}{c}{\textbf{Direct Inference (For Reference)}} \\
\midrule
Gemini-2.5-Pro
  & 256 & 78.84 & 84.88 & 71.84 & 66.84 & 72.40
  & 256 & 86.78 & 83.11 & 76.67 & 82.19 \\
Doubao-1.5-thinking-vision-pro
  & 128 & 80.42 & 83.14 & 71.84 & 59.75 & 69.41
  & 128 & 87.00 & 79.67 & 70.11 & 78.93 \\
GLM-4.6V
  & 128 & 80.42 & 80.23 & 67.48 & 62.23 & 68.74
  & 128 & 83.44 & 74.22 & 60.89 & 72.85 \\
Claude-Opus-4.6
  & 64  & 78.31 & 80.81 & 67.72 & 60.46 & 67.84
  & 64  & 84.89 & 76.56 & 68.78 & 76.74 \\
GPT-4o
  & 32  & 67.72 & 67.44 & 59.22 & 54.79 & 59.61
  & 32  & 82.78 & 69.89 & 64.56 & 72.41 \\
Qwen2.5-VL-72B
  & 16  & 71.43 & 70.35 & 56.55 & 52.30 & 58.64
  & 16  & 74.78 & 64.78 & 58.56 & 66.04 \\
\midrule
\multicolumn{12}{c}{\textbf{With Frame Selection Methods}} \\
\midrule
\addlinespace[1pt]
\multicolumn{12}{@{}l@{}}{\textbf{\textit{Backbone: Qwen3-VL-8B-Instruct}}} \\
\addlinespace[1pt]
\quad Uniform
  & 64.0 & \best{76.72} & \best{77.33} & \rankb{63.83} & 50.35 & 61.71
  & 64.0 & \rankb{79.22} & 64.56 & 56.78 & 66.85 \\
\quad CLIP
  & 53.2 & \rankb{73.54} & \rankb{76.16} & 59.47 & 52.13 & 60.51
  & 62.3 & \best{79.44} & 63.56 & 55.44 & 66.15 \\
\quad AKS
  & 53.1 & 70.90 & 75.58 & 63.11 & \rankb{56.38} & \rankb{62.98}
  & 62.3 & 79.00 & \rankb{64.67} & \rankb{57.33} & \rankb{67.00} \\
\quad FOCUS
  & 64.0 & 72.49 & 68.02 & 61.17 & 52.13 & 59.84
  & 64.0 & 75.78 & 63.67 & 57.00 & 65.48 \\
\quad \textbf{V-Socrate}
  & 56.0 & \best{76.72} & 75.00 & \best{66.02} & \best{60.11} & \best{66.19}
  & 61.7 & 77.67 & \best{66.44} & \best{57.56} & \best{67.22} \\
\addlinespace[2pt]
\multicolumn{12}{@{}l@{}}{\textbf{\textit{Backbone: InternVL3-8B}}} \\
\addlinespace[1pt]
\quad Uniform
  & 64.0 & 69.30 & \best{74.40} & \rankb{58.00} & 50.20 & 58.41
  & 64.0 & \rankb{74.89} & 62.67 & 54.33 & 63.96 \\
\quad CLIP
  & 53.2 & \best{72.50} & 70.90 & 57.00 & \rankb{53.50} & \rankb{59.54}
  & 62.3 & \best{75.00} & 62.44 & 54.33 & 63.93 \\
\quad AKS
  & 53.1 & \rankb{70.90} & 70.30 & 57.30 & 52.50 & 58.86
  & 62.3 & 74.22 & \best{64.56} & 55.33 & \best{64.70} \\
\quad FOCUS
  & 64.0 & 65.60 & 70.30 & 57.80 & 53.00 & 58.49
  & 64.0 & 71.78 & 63.11 & \best{56.67} & 63.85 \\
\quad \textbf{V-Socrate}
  & 56.0 & 68.80 & \rankb{72.70} & \best{61.70} & \best{55.70} & \best{61.56}
  & 61.7 & 74.00 & \rankb{64.33} & \rankb{55.78} & \best{64.70} \\
\addlinespace[2pt]
\multicolumn{12}{@{}l@{}}{\textbf{\textit{Backbone: LLaVA-OneVision-7B}}} \\
\addlinespace[1pt]
\quad Uniform
  & 64.0 & \rankb{65.08} & \rankb{65.70} & 53.64 & 50.00 & 55.27
  & 64.0 & \best{71.00} & \rankb{57.00} & \rankb{50.00} & \best{59.33} \\
\quad CLIP
  & 53.2 & 64.55 & \best{66.86} & 52.18 & 49.65 & 54.75
  & 62.3 & 70.44 & \rankb{57.00} & 48.56 & 58.67 \\
\quad AKS
  & 53.1 & 64.55 & \rankb{65.70} & 52.91 & 49.82 & 54.90
  & 62.3 & \rankb{70.56} & 56.78 & 47.33 & 58.22 \\
\quad FOCUS
  & 64.0 & 63.49 & 65.12 & \rankb{54.61} & \rankb{50.89} & \rankb{55.65}
  & 64.0 & 66.89 & \best{57.44} & \best{51.67} & 58.67 \\
\quad \textbf{V-Socrate}
  & 56.0 & \best{66.67} & 65.12 & \best{55.34} & \best{53.37} & \best{57.37}
  & 61.7 & 70.22 & 56.33 & \rankb{50.00} & \rankb{58.85} \\
\bottomrule
\end{tabular*}
\caption{Main results on LongVideoBench and Video-MME.
Upper: proprietary models under direct inference.
Lower: frame selection methods under matched protocols.
Fr.: average selected frames ($\downarrow$ lower is better).
Accuracy columns ($\uparrow$ higher is better).
S/M/L: Short/Medium/Long.
Best / second-best within each backbone: \textbf{bold} / \underline{underline}.}
\label{tab:main}
\end{table*}

We compare V-Socrate with retrieval-style selectors under matched answerers.
\Results
As shown in Table~\ref{tab:main}, V-Socrate achieves the highest overall
LongVideoBench accuracy with all three answerers ($66.19$, $61.56$, and
$57.37$). On Video-MME, V-Socrate is best with Qwen3-VL, achieving $62.00$
across the $1{,}800$ medium- and long-video questions, $1.33$ points above
Uniform. It ties for best with InternVL and remains competitive with
LLaVA-OneVision. With Qwen3-VL, V-Socrate exceeds
the strongest frame-selection baseline, AKS, by $3.21$ points on
LongVideoBench while passing $56.0$ frames to the answerer, $12.5\%$ fewer than
Uniform. Although the upper block uses different direct-inference input
budgets and is reference-only, V-Socrate with an $8$B open-source answerer
reaches $66.19$, close to Claude-Opus-4.6 ($67.84$) and above GPT-4o ($59.61$).
\Analysis
Using Qwen3-VL-8B within our training-free selection framework, V-Socrate
improves all three downstream answerers on LongVideoBench, with the largest
gains on longer videos. On Video-MME, the improvements are smaller and vary
across answerer backbones. To examine the effect of V-Socrate capacity, we
further evaluate Qwen3.5-9B and Qwen3.5-27B as the Selection/Reflector backbones while
keeping the same three downstream answerers; these results are reported in
Appendix~\ref{app:selector_capacity}.

\subsection{Comparison with agentic video pipelines}
\begin{table}[t]
\centering
\small
\renewcommand{\arraystretch}{1.15}
\setlength{\tabcolsep}{4pt}
\begin{tabular*}{\columnwidth}{@{\extracolsep{\fill}} l rrrr r @{}}
\toprule
& \multicolumn{5}{c}{\textbf{LongVideoBench}} \\
\cmidrule(lr){2-6}
\textbf{Method}
& {15\,s} & {60\,s} & {600\,s} & {3600\,s}
& \textbf{Overall} \\
\midrule
VideoTree & 50.26 & 50.00 & 45.87 & 44.15 & 46.29 \\
VideoSeek & 43.39 & 43.02 & 27.67 & 20.39 & 28.80 \\
DVD       & 49.74 & 48.26 & 46.36 & 40.25 & 44.50 \\
\midrule
\textbf{V-Socrate}
& \textbf{76.72} & \textbf{75.00} & \textbf{66.02} & \textbf{60.11}
& \textbf{66.19} \\
\bottomrule
\end{tabular*}
\caption{Comparison with video-agent pipelines on LongVideoBench.
All methods use Qwen3-VL-8B as the agent/answerer backbone under matched
protocols; V-Socrate is training-free. The best result in each column is shown in \textbf{bold}.}
\label{tab:agents}
\end{table}

We compare V-Socrate with video-agent pipelines under a matched open-source
backbone.
\Results
Under the matched-backbone protocol, V-Socrate also surpasses the reproduced
video-agent pipelines by a wide margin (Table~\ref{tab:agents}). Its overall
score is $66.19$, compared with $46.29$ for VideoTree, $44.50$ for DVD, and
$28.80$ for VideoSeek. The gap persists across duration buckets. At $3600$\,s,
V-Socrate scores $60.11$, while the best competing pipeline reaches $44.15$.
\Analysis
Under the common Qwen3-VL-8B backbone, V-Socrate outperforms the reproduced
pipelines. This comparison evaluates framework transfer under a matched
backbone rather than matched end-to-end inference cost.

\subsection{Exploration dynamics of the Selection Agent}
We analyze how the Selection Agent uses tools on Video-MME trajectories.
\Results
As shown in Figure~\ref{fig:trajectory}, per-tool call counts are broadly
similar across correct and incorrect outcomes (\emph{Locate}: median $3$;
\emph{Extract}/\emph{Reflect}: about $2$;
\emph{Scaffold}: about $1$). Joint co-occurrence shifts only slightly
($\lvert\Delta P\rvert \le 0.04$), and thought length scales with total
tool calls for \emph{both} groups. Appendix~\ref{app:trajectory}
visualizes the typical action order: trajectories open with
\emph{Scaffold}, then interleave \emph{Locate}/\emph{Extract} before
\emph{Reflect}.
\Analysis
Tool-call frequency alone does not distinguish successful trajectories,
suggesting that success depends on where the tools retrieve evidence rather
than how often they are invoked. This finding highlights a useful property of
agentic long-video search: increasing tool-use volume or trace length is
insufficient unless the trajectory localizes decisive evidence before
Reflection.

\subsection{Advantage on longer videos}
We examine duration-bucket accuracy and oracle-keyframe alignment on hour-long videos.
\Results
The gains concentrate on longer videos. On LongVideoBench with Qwen3-VL-8B,
Uniform accuracy collapses from $76.72$ at $15$\,s to $50.35$ at $3600$\,s, a
decrease of $26.37$ points. Even the strongest single-pass selector,
AKS, drops to $56.38$ on the hour-long bucket. V-Socrate retains $60.11$
at $3600$\,s
and exceeds Uniform by $9.76$ points and AKS by $3.73$ points. It is best on
the long-video bucket for all three answerers. The same pattern appears at $600$\,s
($66.02$ vs.\ $63.11$ for AKS).
Figure~\ref{fig:oracle} further shows that this accuracy gap coincides with
better coverage of decisive evidence: on $12$ randomly sampled $3600$\,s questions,
V-Socrate hits the Gemini-nominated oracle keys at mean R@1 ${=} 0.972$,
versus $0.806$ for AKS and $0.278$ for FOCUS.
\Analysis
We construct the oracle as follows (prompt in Appendix~\ref{app:prompts}):
we uniformly sample a $128$-frame grid.
Gemini-2.5-Pro answers the question and marks the necessary and sufficient key
indices. We randomly sample $n{=}12$ hour-long questions for this
illustration. Frames selected by each method are mapped
onto the same grid and scored with R@1 ($\tau{=}1$). Single-pass ranking spreads
frames too thinly and never checks sufficiency. Explore-then-verify search
instead concentrates the budget on the spans that matter.

\subsection{Ablation Analysis}
\begin{table}[t]
  \centering
  \small
  \setlength{\tabcolsep}{1.1pt}
  \renewcommand{\arraystretch}{1.18}
  \begin{tabular}{@{}l c cccc c @{}}
  \toprule
  \textbf{Variant}
    & \textbf{Overall}
    & {15\,s} & {60\,s} & {600\,s} & {3600\,s}
    & \textbf{Fr.}\\
  \midrule
  \textbf{Full model}
    & \textbf{66.19}
    & 76.72 & 75.00 & 66.02 & \textbf{60.11}
    & 56.0\\
  \addlinespace[1pt]
  $-$ Dur.\ routing
    & 64.10
    & 75.13 & 72.67 & 65.05 & 57.09
    & 43.6\\
  $-$ Reflector
    & 54.97
    & 65.61 & 62.21 & 57.52 & 47.34
    & 9.9\\
  $-$ \texttt{Reflector.tools}
    & 64.77
    & 72.49 & 71.51 & 68.69 & 57.27
    & 36.4\\
  $-$ Reflection
    & 60.06
    & 73.02 & 73.26 & 57.28 & 53.72
    & 32.4\\
  \midrule
  \textbf{Uniform sampling} & 61.71 & 76.72 & 77.33 & 63.83 & 50.35 & 64.0 \\
  \bottomrule
  \end{tabular}
  \caption{Structural ablation of V-Socrate on LongVideoBench (Qwen3-VL-8B).
  The Reflector comprises Reflection and \texttt{Reflector.tools};
  ``$-$'' denotes removal of the named component.}
  \label{tab:ablation_arch}
  \end{table}
  
\begin{table}[t]
\centering
\small
\setlength{\tabcolsep}{2pt}
\renewcommand{\arraystretch}{1.18}
\begin{tabular}{@{}l cccc c c c@{}}
\toprule
& \multicolumn{4}{c}{\textbf{Tools}}
& \multicolumn{3}{c}{\textbf{LongVideoBench}} \\
\cmidrule(lr){2-5}\cmidrule(l){6-8}
\textbf{Variant}
  & Loc. & Scaf. & Mot. & Uni.
  & \textbf{Fr.}$\downarrow$
  & \textbf{Overall}$\uparrow$
  & \textbf{$\Delta$} \\
\midrule
Uniform sampling
  & $\circ$ & $\circ$ & $\circ$ & $\circ$
  & 64.0 & 61.71 & $-4.48$ \\
\midrule
\multicolumn{8}{@{}l@{}}{\textit{Leave-one-out}} \\
\quad $-$ Locate
  & $\circ$ & $\bullet$ & $\bullet$ & $\bullet$
  & 44.9 & 61.93 & $-4.26$ \\
\quad $-$ Scaffold
  & $\bullet$ & $\circ$ & $\bullet$ & $\bullet$
  & 33.4 & 63.95 & $-2.24$ \\
\quad $-$ Motion
  & $\bullet$ & $\bullet$ & $\circ$ & $\bullet$
  & 44.0 & 64.92 & $-1.27$ \\
\quad $-$ Uniform
  & $\bullet$ & $\bullet$ & $\bullet$ & $\circ$
  & 43.4 & 66.04 & $-0.15$ \\
\midrule
\textbf{Full V-Socrate}
  & $\bullet$ & $\bullet$ & $\bullet$ & $\bullet$
  & 56.0 & \textbf{66.19} & -- \\
\bottomrule
\end{tabular}
\caption{Ablation on V-Socrate's ReAct toolset on LongVideoBench.
Each row disables one tool (or all tools for Uniform sampling).
$\bullet$/$\circ$: tool on/off. Frames $\downarrow$; $\Delta$: Overall vs.\ Full V-Socrate.}
\label{tab:ablation_tools}
\end{table}

Table~\ref{tab:ablation_arch} ablates duration routing and the Reflector components on LongVideoBench (Qwen3-VL-8B).
Removing routing decreases overall accuracy by $2.09$ points, while removing Reflection with 
\texttt{Reflector.tools} retained causes a larger $6.13$-point drop. Removing the entire Reflector, including 
Reflection and \texttt{Reflector.tools}, produces the largest degradation, from $66.19$ to $54.97$.
These results identify Reflection as the primary contributor within the Reflector.

Table~\ref{tab:ablation_tools} ablates the Selection Agent's ReAct tools under
the same setting. Removing Locate
causes the largest leave-one-out drop ($-4.26$); Scaffold and Motion also help
($-2.24$ and $-1.27$), while Extract\_uniform has a marginal effect
($-0.15$). Lower-frame variants still underperform, indicating that tool
choice, rather than frame count alone, drives accuracy. All leave-one-out variants use fewer frames yet
score below the full model, so the gains come from selecting the \emph{right}
frames rather than simply more of them. Together, routing and Reflection set
\emph{when} and \emph{how hard} to verify, while the toolset determines
\emph{which} evidence can be recovered.


\section{Conclusion}
We presented \textbf{V-Socrate}, a training-free, duration-aware framework that recasts
long-video keyframe selection as a Socratic \emph{explore-then-verify} collaboration. A
Selection Agent explores visual evidence, while an independent Reflector verifies its
proposals, redirecting exploration when the evidence is insufficient and otherwise confirming
the frames for a frozen downstream MLLM. Across three open-source MLLMs on LongVideoBench and
Video-MME, V-Socrate generally improves accuracy over single-pass frame selectors while
providing compact inputs to downstream answerers and outperforms the evaluated video-agent
pipelines under matched open-source backbones. Together, these results support treating
keyframe selection as a verifiable and revisable stage of long-video question answering rather
than as a fixed preprocessing heuristic.

\clearpage
\bibliography{aaai2027}

\clearpage
\appendix
\setcounter{secnumdepth}{2}

\section{V-Socrate Implementation Details}
\label{app:impl}

This appendix expands the Method section with the exact configurations used in
all experiments: Selection/Reflector mechanics, duration routing thresholds,
efficiency mechanisms, and hyperparameters. Both the Selection Agent and the
Reflector use Qwen3-VL-8B-Instruct through separate inference endpoints. This
agent configuration is shared across both benchmarks; only the downstream VLM
endpoint changes across the three answerer evaluations.

\subsection{Video Preprocessor}
\label{app:preprocessor}
Each video is sampled at $1$\,fps and every sampled frame is encoded with a
frozen CLIP ViT-B/32 image encoder~\cite{clip-radford2021learning}. Scene boundaries are obtained
from feature-similarity changes over the CLIP embedding sequence. The resulting
\emph{VideoIndex} stores, per frame, the timestamp, CLIP embedding, and scene
ID, but not decoded pixels. Indices are keyed by a hash of
\texttt{(video\_path, fps, encoder)} and cached to disk, so repeated questions
on the same video reuse the preprocessing at no additional cost.

\subsection{Selection Agent}
\label{app:selection}

The Selection Agent is a VLM that explores the cached VideoIndex in a ReAct
\emph{Think$\rightarrow$Act$\rightarrow$Observe} loop (max $12$ steps,
Table~\ref{tab:hparams}). At each step it emits a thought and a tool call; the
tool returns a compact grid of candidate frames plus a text summary. The agent
maintains an evidence ledger---what has been \emph{seen}, what remains
\emph{missing}, and what to do \emph{next}---and updates it after every
observation. To bound context cost during exploration, visual read-and-discard
replaces the previous observation image with a placeholder after each step
(Appendix~\ref{app:efficiency}). All tools share a uniform result record
(success flag, data, images, summary, and terminal flag) so the loop can treat
them interchangeably.

Typical trajectories follow a breadth-then-precision schedule
(Figure~\ref{fig:app_tool}): almost every run opens with \emph{Scaffold} for
global coverage, jumps with \emph{Locate}, refines via
\emph{Extract\_uniform}/\emph{Extract\_motion}, and closes with
\emph{Reflect}. Successful hand-offs are rarely attempted immediately after
\emph{Scaffold} alone; almost all confirmed sets are preceded by at least one
\emph{Locate} call. The five tools are configured as follows.

\paragraph{Scaffold.}
Scaffold scores scenes against the question and returns a temporally
well-distributed subset of ``skeleton'' frames (Figure~\ref{fig:app_tool_scaffold}).
When the number of scenes exceeds the coverage budget, the timeline is split into
that many contiguous bins and the highest-scoring scene in each bin is selected
(bin-cover); when there are fewer scenes, each scene contributes its best frame
and the remainder is filled by temporal non-maximum suppression under a
minimum-gap constraint. A coverage floor fills any temporal gap larger than a
fraction $\texttt{MAXGAP\_FRAC}=0.06$ of the video with the nearest sampled
frame. The coverage budget is $40$ frames in our configuration, reduced
proportionally for extremely long videos.

\paragraph{Locate.}
Locate performs CLIP text--image retrieval in two stages
(Figure~\ref{fig:app_tool_locate}): it first coarsely retrieves candidate scenes
by scene-centroid similarity (top-$k=3$), then re-samples each matched scene in
the original video at a duration-adaptive frame rate ($10$\,fps for spans
$<5$\,s, $5$\,fps for $<30$\,s, $3$\,fps for $<120$\,s, else $2$\,fps) and
returns its best-matching frame. To prevent premature termination, the
agent is not allowed to hand off immediately after a Locate call.

\paragraph{Extract\_uniform and Extract\_motion.}
Extract\_uniform densely and uniformly samples up to $12$ high-resolution
frames within a relevant span (memory-safe two-pass decoding;
Figure~\ref{fig:app_tool_extract_u}). Extract\_motion computes adjacent-frame
change, selects up to $8$ motion-peak frames with their surrounding context, and
applies a temporal minimum-gap (NMS) of $0.5$--$2.0$\,s to remove
near-duplicates, with a linear-spacing fallback to fill the budget
(Figure~\ref{fig:app_tool_extract_m}).

\paragraph{Reflect (hand-off).}
Reflect (Figure~\ref{fig:app_tool_reflect}) validates that at least
$\texttt{MIN\_SUBMIT\_FRAMES}=3$ decodable frames are present and then hands the
candidate set to the Reflector Agent, terminating the exploration round. A
duplicate-submission guard rejects a new hand-off that overlaps the previously
rejected set by more than $50\%$.

\begin{figure}[t]
\centering
\begin{promptbox}{Scaffold Tool}
\textbf{When:} Global / counting / temporal-reasoning questions where local
search alone may miss required evidence; call once early to anchor
whole-video coverage.\\
\textbf{How:} Returns a query-weighted skeleton that evenly covers the
timeline (scene-balanced), biased toward content related to
\pvar{query}.\\
\textbf{Parameters:}
\begin{itemize}
  \setlength{\itemsep}{1pt}\setlength{\parsep}{0pt}\setlength{\topsep}{2pt}
\item \texttt{query} (string, optional): defaults to the question text.
\item \texttt{budget} (int, default \pvar{scaffold\_budget}): number of
  coverage frames to add.
\end{itemize}
\textbf{Note:} Keep Locate/Extract frames as the precise branch and Reflect
both together.
\end{promptbox}
\caption{Tool schema: \texttt{Scaffold}.}
\label{fig:app_tool_scaffold}
\end{figure}

\begin{figure}[t]
\centering
\begin{promptbox}{Locate Tool}
\textbf{When:} Need to discover \emph{where} query-relevant content occurs.\\
\textbf{How:} CLIP text--image retrieval over scene/frame embeddings;
returns relevant segments and \texttt{best\_frame} IDs.\\
\textbf{Parameters:}
\begin{itemize}
  \setlength{\itemsep}{1pt}\setlength{\parsep}{0pt}\setlength{\topsep}{2pt}
\item \texttt{query} (string, required): natural-language description of
  what to find.
\item \texttt{top\_k} (int, default 3): number of segments to return.
\item \texttt{start\_time} / \texttt{end\_time} (number, optional): restrict
  search to $[\texttt{start\_time}, \texttt{end\_time}]$ seconds.
\end{itemize}
\textbf{Note:} Locate is a pointer, not final evidence---follow with Extract
before Reflect.
\end{promptbox}
\caption{Tool schema: \texttt{Locate}.}
\label{fig:app_tool_locate}
\end{figure}

\begin{figure}[t]
\centering
\begin{promptbox}{Extract\_uniform Tool}
\textbf{When:} Densify a chosen interval; static scenes; balanced regional
coverage.\\
\textbf{How:} Evenly sample frames inside
$[\texttt{start\_time}, \texttt{end\_time}]$.\\
\textbf{Parameters:}
\begin{itemize}
  \setlength{\itemsep}{1pt}\setlength{\parsep}{0pt}\setlength{\topsep}{2pt}
\item \texttt{start\_time}, \texttt{end\_time} (number, required).
\item \texttt{max\_frames} (int, default \pvar{extract\_uniform\_default}).
\end{itemize}
\textbf{Constraint:} Do not use Extract\_uniform to re-survey the whole
video once Scaffold has anchored global coverage.
\end{promptbox}
\caption{Tool schema: \texttt{Extract\_uniform}.}
\label{fig:app_tool_extract_u}
\end{figure}

\begin{figure}[t]
\centering
\begin{promptbox}{Extract\_motion Tool}
\textbf{When:} Action boundaries / state changes (before--peak--after);
temporal ``what happens'' cues.\\
\textbf{How:} Prefer frames with strong visual change inside
$[\texttt{start\_time}, \texttt{end\_time}]$.\\
\textbf{Parameters:}
\begin{itemize}
  \setlength{\itemsep}{1pt}\setlength{\parsep}{0pt}\setlength{\topsep}{2pt}
\item \texttt{start\_time}, \texttt{end\_time} (number, required).
\item \texttt{max\_frames} (int, default \pvar{extract\_motion\_default}).
\end{itemize}
\end{promptbox}
\caption{Tool schema: \texttt{Extract\_motion}.}
\label{fig:app_tool_extract_m}
\end{figure}

\begin{figure}[t]
\centering
\begin{promptbox}{Reflect Tool}
\textbf{When:} Collected frames are sufficient to distinguish all answer
candidates.\\
\textbf{How:} Hand the candidate set to the Reflector for verification.\\
\textbf{Parameters:}
\begin{itemize}
  \setlength{\itemsep}{1pt}\setlength{\parsep}{0pt}\setlength{\topsep}{2pt}
\item \texttt{frame\_ids} (array[int], required): real frame ids returned by
  previous tools (not grid-slot numbers).
\end{itemize}
\end{promptbox}
\caption{Tool schema: \texttt{Reflect}.}
\label{fig:app_tool_reflect}
\end{figure}

\subsection{Reflector Agent}
\label{app:reflector}
The Reflector is a separate VLM endpoint (temperature $0$, max output
$1024$ tokens) that performs Reflection on submitted frames at full resolution. It emits
\texttt{CONFIRM} or \texttt{REJECT} with a structured
\{\textit{reason}, \textit{suggestion}\}; rejections are injected back into the
Selection Agent and the loop continues until CONFIRM or a cap of
$\texttt{max\_reflect\_rejects}=4$, after which the set is force-confirmed. A
single Reflection step sees at most $160$ images (uniformly sub-sampled if exceeded). For
robustness, any inference or parsing failure during Reflection defaults to \texttt{CONFIRM} so
that a single question never stalls a large-scale run. If the step budget is
exhausted on a rejected hand-off, the current candidate pool proceeds to the
duration-keyed exit as a fallback.

After CONFIRM, force-confirmation, or budget fallback, the Reflector invokes
one of three duration-keyed tools in \texttt{Reflector.tools}:
\textbf{Reflector.fill} (videos $<180$\,s) keeps the confirmed frames and adds
uniformly spaced frames---avoiding a $\pm3$-frame neighborhood of kept
frames---up to a target of $56$ frames; \textbf{Reflector.cap}
(videos $\ge 1000$\,s) merges the confirmed frames with the Scaffold frames and,
if the union exceeds $80$ frames, uniformly down-samples the added frames to the
ceiling; \textbf{Reflector.pass\_through} (intermediate length) returns the
confirmed set unshaped.
Defining fill/cap/pass\_through as tools in \texttt{Reflector.tools} 
lets the normal path shape only a verified or force-confirmed set,
while short/long failure modes receive opposite remedies (densify vs.\
cover-and-cap). Under the rare budget fallback, the same Reflector-tool policy operates
on the current candidate pool. Each tool in \texttt{Reflector.tools} retains submitted frames while
optionally adding contextual frames for the downstream answerer.

\subsection{Duration Router}
\label{app:router}
The router maps the video length to a routing profile that (i) injects
length-specific exploration guidance into the Selection Agent (medium/long
videos are prompted to emphasize broad coverage and to locate multiple events
separately) and (ii) sets the Reflector's Reflection strictness (short videos 
use lenient Reflection with a confirm bias; long videos add checks on frame count,
whole-video coverage, and state changes). Prompt routing and Reflector-tool shaping use
separate duration thresholds: the Selection prompt treats videos below $60$\,s
as short, the Reflector adds strict long-video Reflection above $600$\,s, and the
\texttt{Reflector.tools} use the bands reported in Table~\ref{tab:hparams}. 

\subsection{Efficiency Mechanisms}
\label{app:efficiency}
\emph{Visual read-and-discard:} whenever a new visual observation is appended,
the previous image is replaced by a text placeholder, keeping at most one image
in context and bounding exploration's visual tokens to $O(1)$. \emph{Isolated,
bounded Reflection:} Reflector images never enter the Selection Agent context.
\emph{Lazy decoding:} the VideoIndex stores only indices and embeddings; frames
are decoded on demand through an LRU cache of size $128$. \emph{Two-pass
extraction:} frame counts are computed before any decoding so only the ultimately
retained frames are decoded, avoiding materializing thousands of full-resolution
images at once. \emph{Resource release:} each video's decoded frames and
features are released immediately after processing to avoid memory leaks under
high-concurrency evaluation. Decoding is restricted to a single thread per
capture to avoid oversubscription when many videos are processed in parallel.

\subsection{Hyperparameters}
Table~\ref{tab:hparams} summarizes the full configuration.

\begin{table}[h]
\centering
\small
\setlength{\tabcolsep}{1pt}
\renewcommand{\arraystretch}{1.15}
\begin{tabular}{@{}lll@{}}
\toprule
\textbf{Group} & \textbf{Parameter} & \textbf{Value} \\
\midrule
\multirow{2}{*}{Preprocessing}
  & Sampling rate & $1$\,fps \\
  & CLIP encoder & ViT-B/32 \\
\midrule
\multirow{2}{*}{ReAct loop}
  & Max steps & $12$ \\
  & Min hand-off frames & $3$ \\
\midrule
\multirow{2}{*}{Scaffold}
  & Coverage budget & $40$ \\
  & Max-gap fraction & $0.06$ \\
\midrule
\multirow{2}{*}{Locate}
  & Coarse top-$k$ & $3$ \\
  & Dense fps (by span) & $10/5/3/2$ \\
\midrule
\multirow{2}{*}{Extract}
  & Uniform max frames & $12$ \\
  & Motion max frames & $8$ \\
\midrule
\multirow{3}{*}{Reflector}
  & Max rejections & $4$ \\
  & Reflection image limit & $160$ \\
  & Temperature / max tokens & $0$ / $1024$ \\
\midrule
\multirow{2}{*}{Prompt routing}
  & Selection short-video band & $<60$\,s \\
  & Strict-Reflection band & $>600$\,s \\
\midrule
\multirow{3}{*}{\texttt{Reflector.tools}}
  & fill: threshold / target & $<180$\,s / $56$ \\
  & cap: threshold / ceiling & $\ge 1000$\,s / $80$ \\
  & pass-through & $180 \le d < 1000$\,s \\
\midrule
\multirow{2}{*}{Efficiency}
  & Frame LRU cache & $128$ \\
  & Decode threads & $1$ \\
\bottomrule
\end{tabular}
\caption{Full V-Socrate configuration used in all experiments.}
\label{tab:hparams}
\end{table}

\section{Trajectory Analysis on Video-MME}
\label{app:trajectory}

\begin{figure*}[t]
  \centering
  \includegraphics[width=1\textwidth]{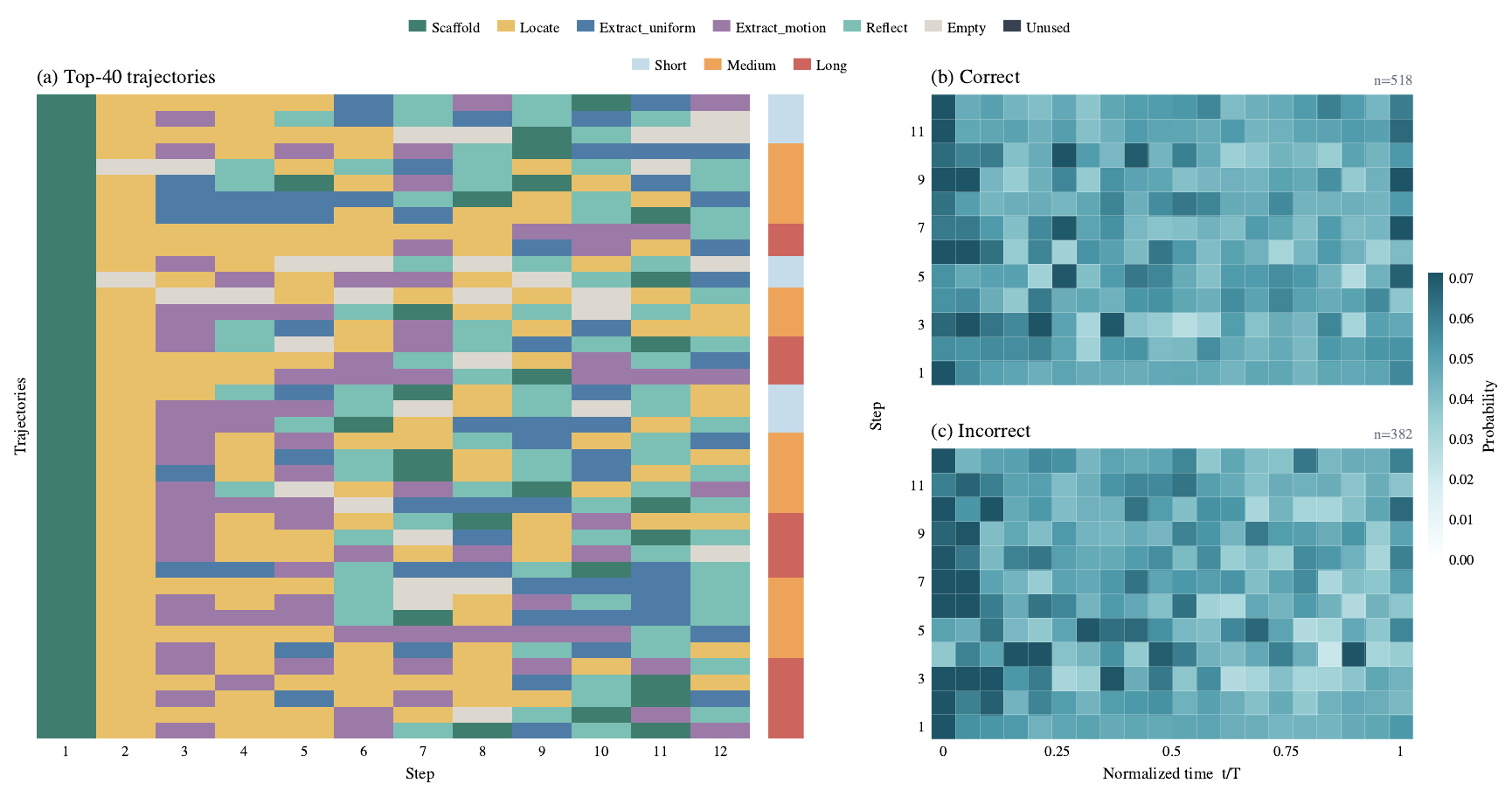}
  \caption{Selection Agent exploration dynamics on Video-MME.
  (a)~The $40$ longest trajectories from the only-V-Socrate-correct subset,
  colored by tool with duration shown in the adjacent strip.
  (b) and (c)~Step occupancy over normalized video time for correct
  ($n{=}518$) and incorrect ($n{=}382$) answers in the long-duration split.
  Trajectories reliably open with \emph{Scaffold} and proceed through
  \emph{Locate}/\emph{Extract} before \emph{Reflect}; correct trajectories
  exhibit a cleaner early-to-late progression.}
  \label{fig:app_tool}
\end{figure*}

The trajectory statistics in Figure~\ref{fig:trajectory} and this section use
the selection traces retained for all $2{,}700$ Video-MME questions evaluated
with Qwen3-VL-8B. Figure~\ref{fig:trajectory} summarizes the complete set.
Figure~\ref{fig:app_tool} provides two complementary views. Panel~(a) shows the
$40$ longest trajectories among the $46$ questions answered correctly only by
V-Socrate and incorrectly by all four retrieval baselines. Panels~(b) and~(c)
use all $900$ questions in the long-duration split, comprising $518$ correct
and $382$ incorrect V-Socrate answers.

Panel~(a) is outcome-conditioned and characterizes trajectories on uniquely
solved questions rather than their population frequency. Panels~(b) and~(c)
provide the population-level comparison for the complete long-duration split.
Correct answers follow a sharper early-to-late diagonal, whereas incorrect
answers are more diffuse. Serialized trace length scales roughly linearly with
the number of tool calls (Figure~\ref{fig:trajectory}, right), so the
$12$-step budget bounds both visual context through read-and-discard and
textual trace length.

\section{Reproduction Details}
\label{app:repro}

\paragraph{Downstream answerers.}
All frame-selection methods are evaluated by feeding their selected frames to
the same frozen answerer under identical decoding settings. We use three
open-source MLLMs---Qwen3-VL-8B-Instruct, InternVL3-8B, and
LLaVA-OneVision-7B---each queried in a multiple-choice format with the
benchmark question, answer options, and the selected frame set, without
subtitles.

\paragraph{Frame-selection baselines.}
Uniform samples a fixed budget of $K{=}64$ frames. CLIP ranks frames by
text--image similarity to the question and keeps the top-scoring ones. AKS and
FOCUS natively score frames with BLIP; we follow the authors' official
implementations but swap only the retriever to CLIP ViT-B/32, preserving each
method's selection algorithm so that differences reflect the selection policy
rather than heterogeneous embedding backbones. Average answerer-side frame
counts are reported as Fr.\ in Table~\ref{tab:main}.

\paragraph{Video-agent baselines.}
We reproduce VideoTree, VideoSeek, and DVD (DeepVideoDiscovery) on
LongVideoBench validation ($1{,}337$ questions / $753$ videos) with
\textbf{Qwen3-VL-8B-Instruct} as both the agent/planner backbone and the
final answerer, under a shared OpenAI-compatible vLLM + nginx endpoint and
\emph{without subtitles}. Shared serving uses multiple vLLM replicas behind
a local load balancer ($512$k context). Per-method details:
\emph{(i)~VideoTree.} We use offline $1$\,fps frames and EVA-CLIP-8B features;
Qwen3-VL captions each frame; breadth expansion scores caption relevance
(\texttt{cap\_score\_lvb}, temperature $0.0$), depth expansion builds the
query-adaptive tree, and QA uses \texttt{qa\_standard\_lvb}.
\emph{(ii)~VideoSeek.} We use tool-guided seeking with
\texttt{overview}/\texttt{skim}/\texttt{focus}; the default settings are
\texttt{max\_steps}${}={}12$, temperature $1.0$, seed $42$,
\texttt{frame\_sampling\_fps}${}={}4$, and overview/skim/focus bases
$16$/$4$/$4$; LVB evaluation disables subtitle input.
\emph{(iii)~DVD.} We decode at $2$\,fps and build a visual clip-caption database
(\texttt{CLIP\_SECS}${}={}10$, \texttt{LITE\_MODE}${}={}$False so captions
come from frames rather than transcripts) with BGE-M3 embeddings; the agent
uses \texttt{global\_browse}/\texttt{clip\_search}/\texttt{frame\_inspect}/
\texttt{finish} with up to $15$ iterations.
These pipelines originally rely on strong proprietary LLMs; the matched
open-source setting isolates framework transfer under a common $8$B
backbone. This yields a controlled comparison against V-Socrate, which
likewise uses Qwen3-VL-8B for selection, Reflection, and answering under a $12$-step /
$4$-rejection budget (Table~\ref{tab:hparams}).

\section{Prompts}
\label{app:prompts}

We release the production prompts from the V-Socrate codebase
(\texttt{prompt/prompt.py}). Runtime variables appear in
typewriter braces (e.g., \pvar{question}).

\begin{figure*}[t]
\centering
\begin{promptbox*}{Selection Agent System Instruction (1/2)}
\textbf{\# Role}\\
You are a Video QA Frame-Selection Agent.
Your goal: navigate through a \pvar{video\_duration}-second video
(\pvar{total\_frames} total frames) using the available tools to collect a
SUFFICIENT set of frames that best answers the question. Selected frames
must provide enough visual evidence to distinguish among ALL answer
candidates.

\vspace{0.3em}
\textbf{\# Question}\\
\pvar{question}

\vspace{0.3em}
\textbf{\# Answer Candidates}\\
\pvar{candidates}

\vspace{0.3em}
\textbf{\# Available Tools}\\
\pvar{tools\_schema}

\vspace{0.3em}
\textbf{\# Output Format}\\
Each turn, output EXACTLY ONE valid JSON object (no markdown fences):\\
\texttt{\{"thought": "...", "action": "<tool>", "params": \{...\}\}}\\
Record key visual observations in \texttt{thought} (images are not retained).

\vspace{0.3em}
\textbf{\# Strategy Guidelines}\\
\pvar{frame\_budget\_section}\\
\pvar{label\_strategy\_section}\\
\pvar{coverage\_precision\_section}\\
\pvar{exploration\_strategy\_section}\\
\pvar{long\_video\_react\_section}\\
\pvar{locate\_query\_design\_section}
\end{promptbox*}
\caption{Selection Agent (ReAct) system instruction, part~1.
Typewriter braces denote runtime variables.}
\label{fig:app_prompt_react_a}
\end{figure*}

\begin{figure*}[t]
\centering
\begin{promptbox*}{Selection Agent System Instruction (2/2)}
\textbf{\# When to Reflect}
\begin{itemize}
  \setlength{\itemsep}{1pt}\setlength{\parsep}{0pt}\setlength{\topsep}{2pt}
\item Short videos ($<$60s): after the first broad pass, Reflect if evidence
  covers candidate distinctions.
\item Medium/long videos: do not Reflect after only 1--2 tool calls; gather
  at least 3--4 Extract calls first.
\item Ask: ``With these frames, can I distinguish the correct answer from
  ALL wrong options?''
\item Temporal questions need frames from different time points.
\end{itemize}
\pvar{reject\_recovery\_section}

\vspace{0.3em}
\textbf{\# Rules}
\begin{itemize}
  \setlength{\itemsep}{1pt}\setlength{\parsep}{0pt}\setlength{\topsep}{2pt}
\item NEVER call Reflect directly after Locate.
\item Start every question with one Scaffold call before zooming in.
\item Use Extract\_uniform for static / coverage; Extract\_motion for
  actions / temporal change.
\item If a tool returns empty results, adjust query or range and retry.
\item Maximum \pvar{max\_steps} steps.
\item \texttt{frame\_ids} must be integer indices returned by tools
  (not grid-slot numbers).
\end{itemize}

\vspace{0.3em}
\textbf{\# Production Scaffold injections (summary)}\\
Coverage first: Scaffold $=$ whole-timeline skeleton; Locate $=$ pointer;
Extract\_uniform $=$ regional densify; Extract\_motion $=$ action boundaries.
Exploration: start with Scaffold; keep whole-video coverage; multiple
Locate calls; for temporal questions Locate each event then Extract\_motion.
After REJECT: switch tools and fill the specific gap named in the rejection.
Duration routing may further inject medium/long awareness paragraphs.
\end{promptbox*}
\caption{Selection Agent (ReAct) system instruction, part~2.}
\label{fig:app_prompt_react_b}
\end{figure*}

\begin{figure*}[t]
\centering
\begin{promptbox*}{Reflector Agent System Instruction}
\textbf{\# Role}\\
You are a Visual Evidence Reviewer for a Video QA system.

\vspace{0.3em}
\textbf{\# Input}\\
You are shown \pvar{n\_frames} frames, INDIVIDUALLY and at FULL RESOLUTION,
in temporal order:\\
\pvar{frame\_positions}\\
These frames form the evidence core reviewed before duration-aware exit
shaping. The exit policy retains confirmed evidence and may add contextual
frames before downstream answering.

\vspace{0.3em}
\textbf{\# Task}\\
The agent selected these frames to answer:\\
``\pvar{question}''\\
Answer candidates:\\
\pvar{candidates}\\
\pvar{long\_video\_section}\pvar{band\_directive}

\vspace{0.3em}
\textbf{\# Review axis --- COVERAGE then PRECISION}
\begin{itemize}
  \setlength{\itemsep}{1pt}\setlength{\parsep}{0pt}\setlength{\topsep}{2pt}
\item COVERAGE: do frames span the relevant timeline, or cluster while the
  question needs whole-video evidence?
\item PRECISION: are decisive frames clear enough to read the needed detail?
\item REJECT if coverage is insufficient (suggest Scaffold /
  Extract\_uniform) OR if key frames are present but unreadable
  (suggest Locate + Extract).
\end{itemize}

\vspace{0.3em}
\textbf{\# Holistic check}\\
``Do these frames give the downstream VLM a real chance to answer
correctly?'' Sufficient, not perfect.\\
\pvar{confirm\_bias\_section}

\vspace{0.3em}
\textbf{\# Tool constraint}\\
Suggestions may use only Scaffold, Locate, Extract\_uniform,
Extract\_motion (no subtitle/speech search).

\vspace{0.3em}
\textbf{\# Output}\\
Single JSON object:\\
CONFIRM: \texttt{\{"status": "CONFIRM"\}}\\
REJECT: \texttt{\{"status": "REJECT", "axis": "<coverage|precision>",
"reason": "...", "suggestion": "<one concrete tool call>"\}}
\end{promptbox*}
\caption{Reflector Agent review prompt (self-route / full-resolution mode).
For videos ${>}600$\,s, a long-video strict-review block is injected.}
\label{fig:app_prompt_reflect}
\end{figure*}

\begin{figure*}[t]
\centering
\begin{promptbox*}{Gemini Oracle Keyframe Prompt}
You are given \pvar{n\_frames} frames sampled UNIFORMLY from a long video,
in temporal order. Frames are labeled Frame~0 .. Frame~\pvar{n\_last}.

\vspace{0.3em}
\textbf{Question:} \pvar{question}\\
\textbf{Options:} \pvar{options}

\vspace{0.3em}
\textbf{Tasks (do BOTH):}
\begin{enumerate}
  \setlength{\itemsep}{1pt}\setlength{\parsep}{0pt}\setlength{\topsep}{2pt}
\item Answer the MCQ; pick exactly one letter from \pvar{letters}.
\item Select the minimal set of frame indices that are
  necessary/sufficient evidence (prefer 3--15; consecutive indices OK).
\end{enumerate}

\vspace{0.3em}
\textbf{Output STRICT JSON only:}
\begin{verbatim}
{"answer": "A",
 "key_frame_indices": [12, 13, 47],
 "key_segments": [{"start": 12, "end": 14, "why": "short reason"}],
 "minimal": true}
\end{verbatim}
Rules: indices $\in [0,\pvar{n\_last}]$; do not invent frames; put complete
JSON first. Used for Figure~\ref{fig:oracle} ($n{=}12$ randomly sampled questions;
R@1 with $\tau{=}1$).
\end{promptbox*}
\caption{Gemini-2.5-Pro oracle prompt for the keyframe-alignment study.}
\label{fig:app_prompt_gemini}
\end{figure*}

\section{Additional Experimental Analyses}
\label{app:additional}

\subsection{V-Socrate Capacity on Video-MME}
\label{app:selector_capacity}

The main experiments use Qwen3-VL-8B for both Selection Agent and Reflector. To
test whether the smaller, backbone-dependent Video-MME gains are limited by
this shared backbone, we replace it with Qwen3.5-9B or Qwen3.5-27B while
keeping the training-free framework, $12$-step/$4$-rejection budget, and three
downstream answerers fixed.

\begin{table}[t]
\centering
\small
\setlength{\tabcolsep}{4pt}
\renewcommand{\arraystretch}{1.15}
\begin{tabular}{@{}l ccc@{}}
\toprule
\textbf{V-Socrate backbone}
  & \textbf{Qwen3-VL}
  & \textbf{InternVL3}
  & \textbf{LLaVA-OV} \\
\midrule
Qwen3-VL-8B
  & 67.22 & 64.70 & 58.85 \\
Qwen3.5-9B
  & 68.59 & 65.70 & 61.26 \\
Qwen3.5-27B
  & \textbf{70.07} & \textbf{66.81} & \textbf{61.96} \\
\bottomrule
\end{tabular}
\caption{Video-MME accuracy with different V-Socrate backbones and fixed
downstream answerers. The backbone is shared by the Selection Agent
and Reflector. The Qwen3-VL-8B row is the main-paper setting.}
\label{tab:selector_capacity}
\end{table}

Table~\ref{tab:selector_capacity} shows monotonic gains as the V-Socrate
backbone scales from $8$B to $9$B and $27$B for all three answerers. Against
the four retrieval baselines in Table~\ref{tab:main}, exact McNemar tests find
significant gains in $4/4$, $3/4$, and $4/4$ comparisons for Qwen3.5-9B with
Qwen3-VL, InternVL3, and LLaVA-OneVision answerers, respectively; Qwen3.5-27B
is significant in all $12/12$ comparisons. We treat these runs as a capacity
analysis rather than a replacement for the main Qwen3-VL-8B setting.

\subsection{Statistical Reliability}
\label{app:stats}

We align predictions by question ID and conduct paired tests for all $24$
answerer--baseline comparisons in Table~\ref{tab:main}. The accuracy difference
is the mean of per-question correctness differences. Confidence intervals use
$100{,}000$ paired bootstrap resamples, and $p$-values use the two-sided exact
McNemar test on discordant pairs.

\begin{table*}[t]
\centering
\scriptsize
\setlength{\tabcolsep}{3.5pt}
\renewcommand{\arraystretch}{1.2}
\begin{tabular*}{\textwidth}{@{\extracolsep{\fill}}l cccc@{}}
\toprule
\textbf{Answerer}
  & \textbf{vs.\ AKS}
  & \textbf{vs.\ Uniform}
  & \textbf{vs.\ CLIP}
  & \textbf{vs.\ FOCUS} \\
\midrule
\multicolumn{5}{@{}l}{\textit{LongVideoBench}} \\
Qwen3-VL
  & \shortstack{\textbf{$+3.22\ [1.20,5.24]$}\\\textbf{$p=.003$}}
  & \shortstack{\textbf{$+4.49\ [2.54,6.43]$}\\\textbf{$p<10^{-4}$}}
  & \shortstack{\textbf{$+5.68\ [3.52,7.93]$}\\\textbf{$p<10^{-4}$}}
  & \shortstack{\textbf{$+6.36\ [4.04,8.68]$}\\\textbf{$p<10^{-4}$}} \\
InternVL3
  & \shortstack{\textbf{$+2.69\ [0.75,4.64]$}\\\textbf{$p=.009$}}
  & \shortstack{\textbf{$+3.14\ [1.20,5.09]$}\\\textbf{$p=.002$}}
  & \shortstack{$+2.02\ [-0.07,4.11]$\\$p=.066$}
  & \shortstack{\textbf{$+3.07\ [0.90,5.24]$}\\\textbf{$p=.007$}} \\
LLaVA-OV
  & \shortstack{\textbf{$+2.47\ [0.30,4.64]$}\\\textbf{$p=.028$}}
  & \shortstack{$+2.09\ [-0.15,4.34]$\\$p=.076$}
  & \shortstack{\textbf{$+2.62\ [0.37,4.86]$}\\\textbf{$p=.028$}}
  & \shortstack{$+1.72\ [-0.60,4.04]$\\$p=.16$} \\
\midrule
\multicolumn{5}{@{}l}{\textit{Video-MME}} \\
Qwen3-VL
  & \shortstack{$+0.22\ [-1.11,1.59]$\\$p=.79$}
  & \shortstack{$+0.37\ [-1.15,1.89]$\\$p=.67$}
  & \shortstack{$+1.07\ [-0.41,2.56]$\\$p=.17$}
  & \shortstack{\textbf{$+1.74\ [0.22,3.26]$}\\\textbf{$p=.028$}} \\
InternVL3
  & \shortstack{$+0.11\ [-1.22,1.44]$\\$p=.91$}
  & \shortstack{$+0.81\ [-0.56,2.22]$\\$p=.27$}
  & \shortstack{$+0.85\ [-0.52,2.22]$\\$p=.25$}
  & \shortstack{$+0.93\ [-0.52,2.37]$\\$p=.23$} \\
LLaVA-OV
  & \shortstack{$+0.59\ [-0.78,1.96]$\\$p=.43$}
  & \shortstack{$-0.41\ [-1.85,1.04]$\\$p=.62$}
  & \shortstack{$+0.15\ [-1.33,1.63]$\\$p=.88$}
  & \shortstack{$+0.15\ [-1.30,1.59]$\\$p=.88$} \\
\bottomrule
\end{tabular*}
\caption{Paired significance tests for all main-table comparisons. Each cell
reports the accuracy difference in percentage points, its $95\%$
paired-bootstrap confidence interval, and the two-sided exact McNemar
$p$-value. Bold indicates $p<0.05$.}
\label{tab:main_significance}
\end{table*}

Table~\ref{tab:main_significance} reports the complete analysis. On
LongVideoBench, V-Socrate is significant in $9/12$ comparisons, with larger
margins on the $600$\,s and $3600$\,s subsets. On Video-MME, only $1/12$
comparisons is significant under the main Qwen3-VL-8B selection setting,
consistent with its smaller and backbone-dependent gains.

\subsection{End-to-End Cost}
\label{app:end_to_end_cost}

We measure end-to-end inference cost with Qwen3-VL-8B on a stratified
$200$-question LongVideoBench sample ($50$ questions per duration group) and
weight each group by its frequency in the full validation set. Computed tokens
include selection, Reflection, and answering after subtracting prefix-cache
hits. Online latency is the sum of per-request service times and excludes
reusable index construction.

\begin{table*}[t]
\centering
\small
\setlength{\tabcolsep}{6pt}
\renewcommand{\arraystretch}{1.15}
\begin{tabular}{@{}l r r r r r r@{}}
\toprule
\textbf{Method}
  & \textbf{Acc.}
  & \textbf{Calls}
  & \textbf{Comp.\ tok.}
  & \textbf{PFLOPs}
  & \textbf{Online (s)}
  & \textbf{Index GPU\,s} \\
\midrule
AKS-CLIP   & 62.98 & 1.0   & 46.3k  & 0.76 & 16.9 & -- \\
Uniform-64 & 61.71 & 1.0   & 55.2k  & 0.91 & 20.6 & -- \\
FOCUS-CLIP & 59.84 & 1.0   & 55.3k  & 0.91 & 20.5 & -- \\
\midrule
VideoSeek  & 28.80 & 14.7  & 47.7k  & 0.78 & 80.0 & -- \\
DVD        & 44.50 & 38.6  & 494.5k & 8.11 & 45.3 & 287.7 \\
VideoTree  & 46.29 & 290.6 & 266.2k & 4.37 & 6.3  & 64.2 \\
\textbf{V-Socrate}
           & \textbf{66.19} & 12.4 & 98.1k & 1.61 & 50.6 & 10.2 \\
\bottomrule
\end{tabular}
\caption{End-to-end cost on LongVideoBench with Qwen3-VL-8B. Accuracy is
measured on all $1{,}337$ questions; costs are measured on a stratified
$200$-question sample and weighted by the full benchmark's duration
distribution. Computed tokens subtract prefix-cache hits. Online latency
excludes reusable index construction; the last column amortizes one-time
indexing over questions sharing a video.}
\label{tab:end_to_end_cost}
\end{table*}

As shown in Table~\ref{tab:end_to_end_cost}, V-Socrate uses $98.1$k computed
tokens per question, about $1.94\times$ the average of AKS-CLIP and
Uniform-64, while outperforming AKS-CLIP by $3.21$ points in the main
evaluation. Its token cost is $2.7\times$ lower
than VideoTree and $5.0\times$ lower than DVD. The reusable CLIP index costs
$10.2$ GPU-seconds per question when amortized over questions sharing a video,
uses no VLM calls, and is cached across questions. As a retrieval-budget
stress test, increasing Uniform, AKS, and FOCUS to at most $96$ frames yields
$63.80$, $64.25$, and $61.11$ accuracy, respectively, still below the
main-paper V-Socrate score of $66.19$.

\subsection{Frame-Matched Reflector Controls}
\label{app:matched_frame}

The structural ablations change the number of frames passed to the answerer.
To isolate this factor, we retain the selections produced with Reflection disabled and add uniformly
spaced frames, either until each question matches its Reflection-enabled counterpart or
until every question reaches the Reflection-enabled variant's mean frame budget.

\begin{table*}[t]
\centering
\small
\setlength{\tabcolsep}{5pt}
\renewcommand{\arraystretch}{1.15}
\begin{tabular}{@{}l r r r r r r@{}}
\toprule
\textbf{Reflection-disabled control}
  & \textbf{Fr.}
  & \textbf{Overall}
  & \textbf{600\,s}
  & \textbf{3600\,s}
  & \textbf{M+L}
  & \textbf{Gap (All / M+L)} \\
\midrule
Native output, \texttt{Reflector.tools} retained
  & 32.4 & 60.06 & 57.28 & 53.72 & 55.22 & $-5.91/-7.89$ \\
\quad Per-question padding to Reflection-enabled frame count
  & 51.3 & 64.55 & 65.78 & 57.80 & 61.17 & $-1.42/-1.94$ \\
\quad Fixed $51$-frame budget
  & 51.0 & 64.10 & 66.99 & 55.50 & 60.35 & $-1.87/-2.76$ \\
\midrule
\texttt{Reflector.tools}-disabled, per-question matched padding
  & 36.4 & 62.98 & 64.81 & 56.38 & 59.94 & $-1.79/-2.15$ \\
\texttt{Reflector.tools}-disabled, fixed $36$-frame budget
  & 36.0 & 64.02 & 65.53 & 54.96 & 59.42 & $-0.75/-2.67$ \\
\bottomrule
\end{tabular}
\caption{Frame-matched controls on LongVideoBench. Reflection-disabled outputs are
padded uniformly, either to the Reflection-enabled variant's per-question frame count
or to its mean budget. M+L combines the $600$\,s and $3600$\,s groups. Gaps
are measured against the corresponding Reflection-enabled variant in the same
controlled run.}
\label{tab:frame_matched_reflector}
\end{table*}

Uniform padding recovers most of the unadjusted accuracy drop, confirming that
frame allocation explains a substantial part of the structural ablation.
Nevertheless, the Reflection-disabled controls remain $0.75$--$1.87$ points lower
overall and $1.94$--$2.76$ points lower on the combined $600$\,s and
$3600$\,s groups at matched frame counts.

\subsection{Frame-Budget Distribution}
\label{app:frame_budget}

\begin{figure*}[t]
  \centering
  \includegraphics[width=0.96\textwidth]{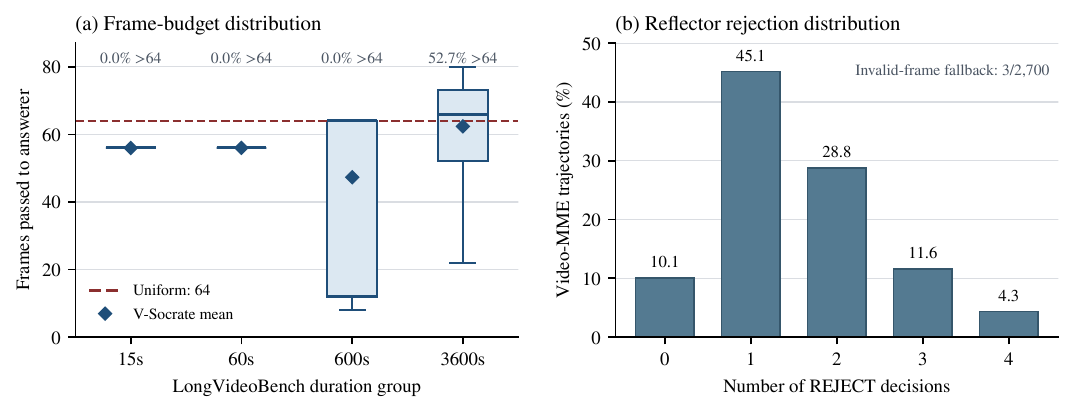}
  \caption{Distributional diagnostics for frame budgeting and Reflection.
  (a)~Question-level V-Socrate frame counts on LongVideoBench. Boxes show the
  interquartile range, center lines show medians, whiskers span the $5$th to
  $95$th percentiles, and diamonds show means. The dashed line marks Uniform's
  fixed $64$-frame budget; labels report the fraction above $64$.
  (b)~Distribution of the number of \texttt{REJECT} decisions over all
  $2{,}700$ Video-MME trajectories. Values above bars are percentages.}
  \label{fig:app_behavioral_diagnostics}
\end{figure*}

Figure~\ref{fig:app_behavioral_diagnostics}(a) complements the dataset-level
mean in Table~\ref{tab:main}. For $3600$\,s questions, the mean is $62.4$, the
median is $66$, and $52.7\%$ of questions exceed $64$ frames; no shorter group
exceeds $64$. The comparison therefore evaluates each selector under its
stated policy rather than a per-question matched budget.

\subsection{Reflector Dynamics}
\label{app:reflector_diagnostics}

Figure~\ref{fig:app_behavioral_diagnostics}(b) shows that $2{,}428$ of
$2{,}700$ trajectories receive at least one rejection, while $4.3\%$ reach the
four-rejection limit. Of the rejected trajectories, $1{,}968$ contain a later
explicit submission. These later submissions retain $42.9\%$ of the first
rejected set and introduce $10.4$ new frames on average. Only three runs use
the invalid-frame fallback. The answer-accuracy effect is reported separately
by the structural ablation in Table~\ref{tab:ablation_arch}.


\end{document}